\documentclass[11pt]{article}
\usepackage{yandex-research}

\usepackage{amsmath,amsfonts,booktabs}

\usepackage{multirow}
\usepackage{multicol}
\usepackage{enumitem}
\usepackage{tcolorbox}
\usepackage{amsthm}

\theoremstyle{definition}
\newtheorem{observation}{Observation}
\newtheorem*{recommendation}{Recommendation}

\hypersetup{
  pdftitle={Benchmarking Graph Self-Supervised Learning for~Node-Level Tasks: Insights and a Strong Baseline},
  pdfauthor={Dmitry Eremeev, Gleb Bazhenov, Oleg Platonov, Artem Babenko, Liudmila Prokhorenkova}
}

\title{Benchmarking Graph Self-Supervised \\ Learning for~Node-Level Tasks: \\ Insights and a Strong Baseline}

\author{
Dmitry Eremeev\textsuperscript{1, 2},\enspace
Gleb Bazhenov\textsuperscript{1, 2},\enspace
Oleg Platonov\textsuperscript{1, 2},\enspace \\
Artem Babenko\textsuperscript{2},\enspace 
Liudmila Prokhorenkova\textsuperscript{2}
}

\affiliations{
\textsuperscript{1}HSE University,\enspace
\textsuperscript{2}Yandex Research
}

\begin{document}
\maketitle

\begin{abstract}
Self-supervised learning (SSL) has received notable attention in the graph machine learning community, enabling the efficient use of unlabeled data.
However, evaluation setups vary significantly across studies, and baseline tuning often receives limited attention, making it difficult to draw reliable conclusions about model performance.
In this paper, we reevaluate four representative graph SSL methods within a unified setup across a diverse set of node classification and regression tasks.
We focus on rigorously tuning both SSL and supervised methods by employing enhanced GNN architectures and comprehensive hyperparameter optimization.
We observe that, contrary to prior literature, two popular generative methods, MaskGAE and GraphMAE, regularly fail to outperform well-tuned supervised baselines under the linear probing evaluation protocol.
In contrast, the contrastive methods BGRL and GRACE consistently perform better than both the generative methods and supervised baselines.
We hypothesize that this discrepancy arises because BGRL and GRACE capture information from both graph structure and node features, whereas MaskGAE and GraphMAE focus on a single source of information.
We support this hypothesis through an analysis on carefully designed synthetic data.
Motivated by our observations, we advocate for designing SSL objectives that capture both feature and structural information.
To verify the effectiveness of this approach, we propose a simple generative method, GrASP, which reconstructs both graph structure and node features.
Despite its simplicity, GrASP outperforms all other evaluated approaches and can be considered a strong baseline in future studies. 
\end{abstract}
\begin{paperlinks}
\paperlink[github.com/yandex-research/grasp]{Code}{https://github.com/yandex-research/grasp}
\end{paperlinks}


\section{Introduction}

Self-supervised learning (SSL) is a powerful paradigm for learning representations in various domains, including computer vision, natural language processing, and graph-structured data. SSL allows for producing useful representations from unlabeled data in a task-agnostic way that may be especially beneficial when the amount of labeled data is limited. In the context of graphs, SSL leverages the inherent structure of data to learn meaningful node- or graph-level embeddings that can be adapted for various downstream tasks such as node and graph classification or link prediction~\citep{wu2021self,liu2022graph,xie2022self}.

In this work, we conduct a thorough evaluation of several representative graph self-supervised learning methods with a focus on node-level prediction. Our evaluation is conducted on 12 diverse datasets from various domains, covering both homophilous and heterophilous graphs with homogeneous and heterogeneous node features. We pay special attention to carefully tuning both the supervised baselines and the considered graph SSL methods. For this, we employ thorough hyperparameter search that has received limited attention in prior works, and utilize architectural enhancements that have proven to be effective for graph learning problems.

Our evaluation reveals a surprising outcome. Under the standard evaluation protocol of linear probing, representative generative methods, namely, MaskGAE and GraphMAE, regularly fail to outperform well-tuned supervised baselines, while contrastive methods GRACE and BGRL often have better performance than both the supervised baseline and generative methods. 
At the same time, full finetuning allows all the considered methods to surpass the supervised baseline, proving that they are able to capture some useful information.

One would expect that whether a self-supervised learning method has a better or worse performance, especially under linear probing, is related to the amount of useful signal captured during the pretraining phase. Thus, to deepen our understanding of graph SSL methods, we conduct analysis on carefully designed synthetic data that allows for investigating what type of information is captured by a given model. Specifically, we analyze the quality of node features and graph structure reconstruction from the model embeddings. We find that MaskGAE and GraphMAE primarily focus on a single characteristic, either graph structure or node features. Meanwhile, contrastive methods are capable of capturing information from both sources. In particular, we observe that contrastive methods with feature augmentations can capture information about graph structure, while structure augmentations lead to improved node feature reconstruction. We hypothesize that this ability to capture both types of signals contributes to the strong performance of the considered contrastive methods.

Based on our observations, we advocate for designing future graph self-supervised learning methods so that they capture information about both graph structure and node features. To verify the validity of this approach, we propose a simple generative method that directly follows our recommendation. We name this method GrASP: \underline{Gr}aph \underline{A}ttribute and \underline{S}tructure \underline{P}rediction. Its naive version GrASP$_{\text{naive}}$ directly combines MaskGAE and GraphMAE losses, while preserving all their design choices. 
This naive version already outperforms both MaskGAE and GraphMAE, as well as the supervised baseline.
By further reducing the complexity of certain design choices, we obtain GrASP and show that it outperforms all other considered approaches, while being surprisingly simple.

Overall, our contributions can be summarized as follows:
\vspace{-6pt}
\begin{itemize}[leftmargin=20pt]
\setlength\itemsep{1pt}
\item We conduct a thorough empirical comparison of graph SSL methods and show that better benchmarking practices can affect the evaluation results.
\item We provide an analysis of information captured by different methods and its effect on downstream performance, using both real and synthetic data.
\item Based on our insights, we give a very simple yet often overlooked recommendation: graph SSL methods should capture information about both graph structure and node features.
\item We propose GrASP, a simple and effective generative method that explicitly captures both types of information, outperforms all other considered approaches, and can serve as a strong baseline in future studies.
\end{itemize}

\section{Background on graph self-supervised learning}\label{section:background}

Graph self-supervised learning is a powerful technique that allows one to effectively exploit unlabeled data, which is especially useful when the labeled data is scarce. There are many works dedicated to this topic~--- see, for example, the following surveys by \citet{wu2021self, xie2022self, liu2022graph, zhao2024survey}. Arguably, two key approaches in graph SSL are contrastive and generative~\citep{wu2021self}. 

\paragraph{Contrastive approaches} Contrastive methods learn representations by contrasting similar and dissimilar pairs (of nodes or graphs), and many contrastive methods heavily rely on augmentations for generating similar pairs~\citep{DGI, GRACE, MVGRL, GCLEmpiricalStudy}. Employing appropriate augmentations can be crucial; thus, several works aim to improve the quality of augmentations~\citep{GCA, JOAO}, while other works propose to eliminate the need for augmentations altogether~\citep{SimGRACE}. Another challenge in graph contrastive learning is scalability, as classic contrastive methods require a large number of negative samples in order to work well. Thus, another line of research is dedicated to alleviating the need for negative samples~\citep{BGRL, GBT, SGCL}.

\paragraph{Generative approaches} Generative methods learn to generate or reconstruct data like graph structure and node features. While these methods originated with (variational) graph autoencoders~\citep{GAE}, further focus has moved to masked autoencoders, which employ partial input masking in order to make the reconstruction task more challenging~\citep{GraphMAE, MaskGAE, GraphMAE2, Bandana}. Other generative approaches include autoregressive reconstruction~\citep{GPTGNN} and diffusion-based methods~\citep{DirectionalDiffusion, Graffe}.

\paragraph{Connecting graph SSL paradigms}
MaskGAE~\citep{MaskGAE} connects graph structure reconstruction to contrastive learning and uses this connection to motivate masked edge reconstruction. lrGAE~\citep{lrGAE} extends this perspective to both structure and feature reconstruction, interpreting graph autoencoders as implicitly contrasting paired subgraph views and organizing their design choices within a unified framework. Taking a different perspective, GCMAE~\citep{GCMAE} treats generative and contrastive learning as complementary objectives and combines them through a shared encoder.

\paragraph{Representative methods} Let us describe in more detail some specific representative methods of both generative and contrastive approaches that we consider in this work.

GRACE~\citep{GRACE} is a classical graph contrastive learning method. It first generates two correlated views of a graph by applying augmentations and then leverages contrastive loss for node-level representations. If two nodes from two augmented views were obtained from the same node in the initial graph, they are considered to be a positive pair, and all the other node pairs are treated as negative pairs. For augmentation, GRACE employs edge masking that uniformly at random removes some edges from a graph, and node feature masking that samples a subset of features and replaces them with zeros for all nodes.

BGRL~\citep{BGRL} is an adaptation of standard BYOL~\citep{BYOL} to the graph domain, and it is another representative contrastive learning method. BGRL effectively alleviates the need for negative examples by leveraging the bootstrap mechanism to obtain useful representations. More specifically, BGRL proposes to learn an online GNN by predicting the outputs of the target GNN, and the target GNN is constructed as the exponential moving average of the online GNN. The online and target GNNs have two different augmented views of the initial graph as inputs. For augmentation, BGRL utilizes edge masking and node feature masking, similarly to GRACE.

MaskGAE \citep{MaskGAE} is a representative generative method that utilizes structure reconstruction as an SSL task. MaskGAE selects a mask of edges using either uniform sampling or random-walk-based sampling. The selected edges are removed from the graph. After that, a GNN is applied to the remaining graph in order to obtain the node representations, which are further used to reconstruct masked edges and predict node degrees in the masked graph.

GraphMAE \citep{GraphMAE} is another representative generative method. Unlike MaskGAE which relies on reconstructing structural information, GraphMAE leverages feature reconstruction as an objective. Specifically, it first samples a set of nodes and replaces all features in these nodes with a learnable mask. Then, a GNN encoder is applied to obtain node representations. After that, GraphMAE re-masks these representations, applies a GNN decoder to reconstruct the features, and uses a scaled cosine error loss.

\section{Evaluating graph self-supervised learning methods}\label{section:evaluation}

We begin with a thorough evaluation of representative graph self-supervised learning methods in a unified setup. In this evaluation, we pay special attention to making the results reliable by considering diverse datasets and carefully tuning both supervised baselines and the considered graph SSL methods.

\paragraph{Supervised baselines} As supervised baselines, we select four classic message-passing neural networks that are frequently used in graph ML studies --- GCN~\citep{kipf2017semi}, GraphSAGE~\citep{hamilton2017inductive}, GAT~\citep{velivckovic2018graph} and Graph Transformer\footnote{This version of GT uses only local attention to the node's neighbors.}~(GT)~\citep{shi2021masked}.

As shown by \citet{CGASB}, classic GNNs are often undertuned, and simple architectural enhancements together with hyperparameter optimization can greatly affect their performance. Thus, we augment all the considered models with residual connections~\citep{he2016deep}, layer normalization~\citep{ba2016layer}, and dropout~\citep{hinton2012improving}. We also use a two-layer MLP instead of just a linear layer after each neighborhood aggregation layer. Additionally, we separate ego- and neighbor-embeddings in the neighborhood aggregation layers, similar to the way this is done in GraphSAGE~\citep{hamilton2017inductive}. This separation was shown to be highly effective for heterophilous datasets~\citep{zhu2020beyond,platonov2023critical}.

\paragraph{Self-supervised methods}

Following our discussion in Section \ref{section:background}, we select the following representative graph SSL methods for evaluation: GRACE~\citep{GRACE} and BGRL~\citep{BGRL} that are two contrastive methods, along with GraphMAE~\citep{GraphMAE} and MaskGAE~\citep{MaskGAE} that represent generative approaches.

For the evaluation of SSL models on downstream tasks, we employ two strategies. 
The first one is linear probing, the strategy commonly used in the literature~\citep{GRACE, BGRL, GraphMAE, MaskGAE}, where the pretrained GNN model is frozen, and a linear classifier or regressor is trained on top of the representations of the last layer of the pretrained model. 
The second strategy is full finetuning, where a linear prediction head is applied to the node representations produced by the pretrained GNN encoder, and all parameters of the encoder and the prediction head are jointly optimized on the downstream task.

To provide a fair comparison, we re-implement all the considered methods in a unified codebase, ensuring that they have exactly the same evaluation protocol, including dataset splits, implementation details of GNN architectures and linear probing, etc. For SSL methods, we employ the same GNN models as for the supervised baselines.

\paragraph{Hyperparameter optimization} 

We optimize the hyperparameters of the considered baselines with Optuna~\citep{akiba2019optuna}. Specifically, we run 100 trials of TPESampler with 20 initial trials and optimize the dropout rate, the number of layers, the dimension of hidden layers, and the learning rate. Further details, including hyperparameter search spaces, are described in Appendix~\ref{appendix:evaluation}.

We employ the same hyperparameter optimization for the GNN backbones used by SSL methods as for their standard supervised counterparts. However, various SSL methods have their own hyperparameters that affect the difficulty and effectiveness of the associated pretraining procedure, so we additionally include these hyperparameters in the optimization (see details in Appendix \ref{appendix:evaluation}).

\begin{table*}[t!]
\caption{Key statistics of the considered graph datasets. In the feature type column, ``tabular'' denotes heterogeneous numerical and categorical features, and ``BoW'' denotes bag-of-words representations.
}
\label{tab:dataset-statistics}
\vspace{-10pt}
\begin{center}
\resizebox{\textwidth}{!}{
\begin{tabular}{lrrrrrccc}
\toprule
name & \multicolumn{1}{c}{\# nodes} & \multicolumn{1}{c}{\# edges} & \multicolumn{1}{c}{\# features} & mean degree & \# classes & homophily & feature type \\
\midrule
\texttt{artnet-exp} & $50{,}405$ & $280{,}348$ & 75 & 11.1 & 2 & no & tabular \\
\texttt{artnet-views} & $50{,}405$ & $280{,}348$ & 50 & 11.1 & -- & no & tabular \\
\texttt{city-roads-M} & $57{,}073$ & $107{,}104$ & 26 & 3.8 & -- & yes & tabular \\
\texttt{tolokers-2} & $11{,}758$ & $519{,}000$ & 16 & 88.3 & 2 & no & tabular \\
\texttt{amazon-computers} & $13{,}752$ & $245{,}861$ & $767$ & $35.76$ & $10$ & yes & BoW \\
\texttt{amazon-photo} & $7{,}650$ & $119{,}081$ & $745$ & $31.13$ & $8$ & yes & BoW \\
\texttt{amazon-ratings} & $24{,}492$ & $93{,}050$ & $300$ & $7.6$ & $5$ & no & embedding \\
\texttt{citeseer} & $3{,}327$ & $4{,}552$ & $3{,}703$ & $2.74$ & $6$ & yes & BoW \\
\texttt{cora} & $2{,}708$ & $5{,}278$ & $1{,}433$ & $3.9$ & $7$ & yes & BoW \\
\texttt{facebook} & $22{,}470$ & $170{,}823$ & $128$ & $15.2$ & $4$ & yes & embedding \\
\texttt{lastfm-asia} & $7{,}624$ & $27{,}806$ & $128$ & $7.29$ & $18$ & yes & embedding \\
\texttt{pubmed} & $19{,}717$ & $44{,}324$ & $500$ & $4.5$ & $3$ & yes & embedding \\
\bottomrule
\end{tabular}
}
\end{center}
\end{table*}

\paragraph{Datasets} We select the following representative graph datasets:
\texttt{cora}, \texttt{citeseer}, and \texttt{pubmed} are three popular citation networks~\citep{giles1998citeseer, mccallum2000automating, sen2008collective, namata2012query, yang2016revisiting};
\texttt{lastfm-asia} and \texttt{facebook} are social networks \citep{rozemberczki2020characteristic,rozemberczki2021multi};
\texttt{amazon-photo} and \texttt{amazon-computers} are popular co-purchasing networks~\citep{shchur2018pitfalls}; \texttt{amazon-ratings} is a heterophilous graph dataset from \citet{platonov2023critical}; \texttt{artnet-exp}, \texttt{artnet-views}, \texttt{city-roads-M}, \texttt{tolokers-2} are four datasets from the recently proposed GraphLand benchmark~\citep{GraphLand} that provides diverse graph datasets from a range of different real-world industrial applications.

The dataset statistics are shown in Table~\ref{tab:dataset-statistics}. Importantly, our datasets cover both homophilous and heterophilous settings. In homophilous graphs, edges tend to connect similar nodes, i.e., those with the same class label. The opposite of homophily is heterophily, and there is a growing discussion on the necessity of developing specialized models tailored specifically for heterophilous settings \citep{zhu2020beyond, ma2021homophily, luan2022revisiting, platonov2023critical}.
Among our datasets, \texttt{artnet-exp}, \texttt{artnet-views}, \texttt{tolokers-2} and \texttt{amazon-ratings} are heterophilous, and the remaining ones are homophilous. Our evaluation includes datasets with tabular (heterogeneous) node features typical for practical applications. These datasets were recently proposed by~\citet{GraphLand} to draw the attention of the graph machine learning community to more realistic settings.

For the GraphLand datasets, we use the official \texttt{RL} (Random Low) split with 10\%/10\%/80\% proportions for train/validation/test, and for the remaining datasets, we use random stratified splits with the same proportions, following a split ratio often used in graph SSL literature~\citep{GRACE, BGRL}. The labels of the training set are used to train supervised baselines, finetune SSL-pretrained models, or perform linear probing on them. The validation labels are used for early stopping and hyperparameter optimization. We report the performance metrics computed on the test part. Note that we consider a transductive setup, where all nodes in the dataset are known in advance and can be used as model inputs. In particular, during the SSL pretraining stage, we can exploit all the graph nodes as we do not use their labels, relying instead only on the node features and graph structure.

We measure average precision for binary classification, accuracy for multiclass classification, and $R^2$ for regression tasks. For each dataset, we use one data split that is shared across all methods and all runs. For each method, when optimal hyperparameters are obtained, we re-evaluate it 10 times with different random seeds affecting model initialization and randomness during training (like dropout or masks) and report the corresponding mean and standard deviation of the test metric.

\paragraph{Results}

\begin{table*}[t!]
\caption{
Comparing SSL methods on downstream problems.
We use linear probing (LP) or full finetuning (FT) adaptation strategies.
We report average precision for binary classification, accuracy for multiclass classification and $R^2$ for regression tasks.
In the last column, we report the average rank (AR) for each method over all datasets but within a specific model (GCN, GraphSAGE, GAT or GT).
For each column and model, we highlight \textcolor{red}{first}, \textcolor{blue}{second} and \textcolor{violet}{third} best results with a color.
}
\label{tab:main-results}
\vspace{-8pt}
\begin{center}
\resizebox{\textwidth}{!}{
\begin{tabular}{clccccccccccccc}
\toprule
& Method & \texttt{artnet-exp} & \texttt{artnet-views} & \texttt{city-roads-M} & \texttt{tolokers-2} & \texttt{computers} & \texttt{photo} & \texttt{ratings} & \texttt{citeseer} & \texttt{cora} & \texttt{facebook} & \texttt{lastfm-asia} & \texttt{pubmed} & \textbf{AR} \\
\midrule
\multicolumn{15}{c}{Results for GCN} \\
\midrule
& GCN & $46.16 \pm 0.42$ & $54.66 \pm 0.21$ & $57.63 \pm 0.51$ & $55.43 \pm 0.68$ & $89.72 \pm 0.19$ & $93.89 \pm 0.21$ & $40.71 \pm 0.86$ & $71.77 \pm 0.36$ & $81.18 \pm 0.51$ & $92.88 \pm 0.19$ & $81.24 \pm 0.58$ & $86.66 \pm 0.15$ & $\mathbf{8.50}$ \\
\midrule
\multirow{5}{*}{\rotatebox{90}{LP}} & GRACE & $46.41 \pm 0.31$ & $61.60 \pm 0.13$ & $57.99 \pm 0.46$ & $58.33 \pm 1.55$ & $91.07 \pm 0.19$ & $94.58 \pm 0.19$ & $40.63 \pm 0.23$ & \textcolor{blue}{$72.28 \pm 0.54$} & $82.06 \pm 0.37$ & $92.56 \pm 0.23$ & $84.52 \pm 0.49$ & \textcolor{red}{$88.70 \pm 0.14$} & $\mathbf{5.50}$ \\
& BGRL & $43.66 \pm 1.08$ & \textcolor{violet}{$61.66 \pm 0.22$} & $57.34 \pm 0.45$ & $58.95 \pm 2.13$ & $91.27 \pm 0.22$ & $94.58 \pm 0.27$ & $39.20 \pm 0.35$ & $70.74 \pm 0.96$ & $82.47 \pm 0.92$ & $91.78 \pm 0.28$ & $82.56 \pm 0.50$ & $87.91 \pm 0.30$ & $\mathbf{6.92}$ \\
& GraphMAE & $44.01 \pm 0.35$ & $53.14 \pm 0.29$ & $57.73 \pm 0.28$ & $57.23 \pm 0.48$ & $90.43 \pm 0.21$ & $93.89 \pm 0.28$ & $40.31 \pm 0.19$ & $70.29 \pm 0.48$ & $80.56 \pm 0.82$ & $87.53 \pm 0.38$ & $77.55 \pm 0.50$ & $85.28 \pm 0.15$ & $\mathbf{9.92}$ \\
& MaskGAE & \textcolor{blue}{$49.98 \pm 0.48$} & \textcolor{blue}{$61.93 \pm 0.18$} & $57.31 \pm 0.42$ & $58.74 \pm 0.72$ & $88.62 \pm 0.45$ & $93.31 \pm 0.28$ & $41.13 \pm 0.30$ & $68.69 \pm 0.58$ & $83.55 \pm 0.48$ & $91.24 \pm 0.12$ & \textcolor{violet}{$86.30 \pm 0.23$} & $87.23 \pm 0.17$ & $\mathbf{7.00}$ \\
& GrASP & \textcolor{red}{$50.87 \pm 0.22$} & \textcolor{red}{$62.69 \pm 0.09$} & \textcolor{blue}{$59.35 \pm 0.23$} & \textcolor{violet}{$59.76 \pm 0.91$} & \textcolor{blue}{$91.88 \pm 0.20$} & \textcolor{red}{$95.01 \pm 0.22$} & $41.43 \pm 0.24$ & \textcolor{red}{$73.00 \pm 0.40$} & \textcolor{red}{$84.49 \pm 0.74$} & $92.99 \pm 0.14$ & \textcolor{blue}{$86.69 \pm 0.26$} & \textcolor{blue}{$88.04 \pm 0.28$} & \textcolor{red}{$\mathbf{2.00}$} \\
\midrule
\multirow{5}{*}{\rotatebox{90}{FT}} & GRACE & $44.78 \pm 0.58$ & $60.15 \pm 0.24$ & $58.24 \pm 0.46$ & $58.14 \pm 0.39$ & \textcolor{red}{$91.98 \pm 0.18$} & $94.56 \pm 0.25$ & $41.11 \pm 1.00$ & $71.17 \pm 0.83$ & $81.08 \pm 0.57$ & \textcolor{red}{$93.44 \pm 0.17$} & $85.00 \pm 0.79$ & $87.93 \pm 0.22$ & $\mathbf{5.50}$ \\
& BGRL & $44.72 \pm 0.65$ & $59.43 \pm 0.49$ & $58.45 \pm 0.41$ & $58.62 \pm 0.74$ & $91.36 \pm 0.21$ & $94.48 \pm 0.32$ & $41.16 \pm 0.39$ & $71.79 \pm 0.53$ & \textcolor{blue}{$83.86 \pm 0.65$} & \textcolor{blue}{$93.22 \pm 0.20$} & $82.14 \pm 0.42$ & $87.52 \pm 0.24$ & $\mathbf{5.50}$ \\
& GraphMAE & $47.44 \pm 0.42$ & $58.15 \pm 0.75$ & $58.12 \pm 0.15$ & $55.83 \pm 1.33$ & $90.59 \pm 0.41$ & \textcolor{violet}{$94.66 \pm 0.15$} & \textcolor{blue}{$41.53 \pm 0.52$} & $71.13 \pm 0.78$ & $80.97 \pm 0.85$ & $92.94 \pm 0.25$ & $81.76 \pm 0.35$ & $87.03 \pm 0.19$ & $\mathbf{6.67}$ \\
& MaskGAE & \textcolor{violet}{$49.45 \pm 0.75$} & $60.40 \pm 0.48$ & \textcolor{violet}{$59.33 \pm 0.33$} & \textcolor{blue}{$59.83 \pm 0.83$} & $90.50 \pm 0.49$ & $94.36 \pm 0.42$ & \textcolor{red}{$42.69 \pm 0.32$} & $71.02 \pm 1.25$ & $79.88 \pm 5.16$ & $92.81 \pm 0.21$ & \textcolor{red}{$86.78 \pm 0.51$} & $87.55 \pm 0.29$ & \textcolor{violet}{$\mathbf{5.33}$} \\
& GrASP & $47.32 \pm 1.27$ & $61.12 \pm 0.65$ & \textcolor{red}{$59.48 \pm 0.66$} & \textcolor{red}{$60.26 \pm 1.23$} & \textcolor{violet}{$91.87 \pm 0.20$} & \textcolor{blue}{$94.77 \pm 0.17$} & \textcolor{violet}{$41.50 \pm 1.01$} & \textcolor{violet}{$71.89 \pm 0.36$} & \textcolor{violet}{$83.78 \pm 0.52$} & \textcolor{violet}{$93.19 \pm 0.84$} & $86.14 \pm 0.37$ & \textcolor{violet}{$87.98 \pm 0.17$} & \textcolor{blue}{$\mathbf{3.00}$} \\
\midrule
\multicolumn{15}{c}{Results for GraphSAGE} \\
\midrule
& GraphSAGE & $45.57 \pm 0.35$ & $51.34 \pm 0.26$ & $57.76 \pm 0.31$ & $53.96 \pm 0.55$ & $88.58 \pm 0.27$ & $93.85 \pm 0.28$ & $41.49 \pm 0.29$ & $71.45 \pm 0.44$ & $82.17 \pm 0.77$ & $92.91 \pm 0.12$ & $83.52 \pm 0.20$ & $85.98 \pm 0.12$ & $\mathbf{8.42}$ \\
\midrule
\multirow{5}{*}{\rotatebox{90}{LP}} & GRACE & $45.05 \pm 0.51$ & \textcolor{blue}{$60.96 \pm 0.14$} & $58.43 \pm 0.20$ & \textcolor{blue}{$60.39 \pm 0.92$} & \textcolor{violet}{$91.68 \pm 0.13$} & $94.48 \pm 0.26$ & $40.62 \pm 0.29$ & $71.54 \pm 0.92$ & \textcolor{violet}{$83.33 \pm 0.83$} & $92.01 \pm 0.23$ & $85.34 \pm 0.46$ & \textcolor{red}{$88.79 \pm 0.23$} & $\mathbf{5.17}$ \\
& BGRL & $42.61 \pm 1.07$ & $60.34 \pm 0.12$ & $56.65 \pm 0.54$ & $57.26 \pm 0.80$ & $91.02 \pm 0.17$ & \textcolor{blue}{$94.57 \pm 0.24$} & $40.72 \pm 0.33$ & $71.75 \pm 0.51$ & $82.14 \pm 0.92$ & $92.62 \pm 0.24$ & $84.58 \pm 0.30$ & \textcolor{blue}{$88.50 \pm 0.15$} & $\mathbf{6.33}$ \\
& GraphMAE & $45.45 \pm 0.78$ & $53.19 \pm 0.34$ & $58.02 \pm 0.26$ & $56.85 \pm 0.62$ & $90.29 \pm 0.33$ & $93.94 \pm 0.23$ & $40.78 \pm 0.36$ & $70.31 \pm 0.26$ & $78.93 \pm 1.11$ & $89.32 \pm 0.31$ & $81.64 \pm 0.35$ & $84.99 \pm 0.43$ & $\mathbf{9.25}$ \\
& MaskGAE & \textcolor{red}{$50.80 \pm 0.33$} & \textcolor{violet}{$60.44 \pm 0.22$} & $56.93 \pm 0.31$ & $56.84 \pm 0.96$ & $90.18 \pm 0.34$ & $93.44 \pm 0.24$ & $41.79 \pm 0.42$ & $70.08 \pm 0.58$ & $81.37 \pm 1.49$ & $91.39 \pm 0.23$ & \textcolor{violet}{$86.38 \pm 0.46$} & $87.29 \pm 0.12$ & $\mathbf{7.50}$ \\
& GrASP & \textcolor{blue}{$50.08 \pm 0.28$} & \textcolor{red}{$61.58 \pm 0.33$} & $58.65 \pm 0.36$ & \textcolor{violet}{$59.71 \pm 0.48$} & \textcolor{blue}{$91.91 \pm 0.10$} & \textcolor{red}{$95.05 \pm 0.47$} & $41.44 \pm 0.33$ & \textcolor{red}{$72.22 \pm 0.38$} & \textcolor{blue}{$84.11 \pm 0.74$} & $93.13 \pm 0.10$ & $86.32 \pm 0.52$ & \textcolor{violet}{$88.18 \pm 0.16$} & \textcolor{red}{$\mathbf{3.08}$} \\
\midrule
\multirow{5}{*}{\rotatebox{90}{FT}} & GRACE & $44.19 \pm 1.13$ & $58.31 \pm 0.29$ & \textcolor{blue}{$59.86 \pm 0.90$} & $58.60 \pm 1.48$ & \textcolor{red}{$92.00 \pm 0.12$} & $94.20 \pm 0.23$ & \textcolor{red}{$42.44 \pm 0.38$} & \textcolor{violet}{$71.87 \pm 0.64$} & $81.42 \pm 0.88$ & \textcolor{blue}{$93.42 \pm 0.14$} & $85.60 \pm 0.36$ & $87.98 \pm 0.21$ & \textcolor{violet}{$\mathbf{4.67}$} \\
& BGRL & $41.51 \pm 2.46$ & $58.69 \pm 0.50$ & $57.90 \pm 0.39$ & $56.39 \pm 1.22$ & $91.66 \pm 0.19$ & \textcolor{violet}{$94.56 \pm 0.25$} & $40.68 \pm 0.40$ & $71.24 \pm 1.03$ & $82.95 \pm 0.66$ & \textcolor{red}{$93.64 \pm 0.12$} & $84.32 \pm 0.44$ & $87.76 \pm 0.21$ & $\mathbf{6.58}$ \\
& GraphMAE & $45.59 \pm 0.42$ & $54.16 \pm 0.45$ & $58.81 \pm 0.41$ & $57.56 \pm 0.52$ & $91.21 \pm 0.27$ & $94.46 \pm 0.36$ & \textcolor{violet}{$42.22 \pm 0.49$} & $71.21 \pm 0.78$ & $81.50 \pm 1.10$ & \textcolor{violet}{$93.41 \pm 0.18$} & $83.36 \pm 0.63$ & $86.97 \pm 0.22$ & $\mathbf{6.33}$ \\
& MaskGAE & \textcolor{violet}{$49.40 \pm 0.64$} & $58.52 \pm 0.24$ & \textcolor{violet}{$59.40 \pm 0.32$} & $59.36 \pm 0.54$ & $90.37 \pm 0.23$ & $94.39 \pm 0.23$ & $42.18 \pm 0.49$ & \textcolor{blue}{$71.93 \pm 0.73$} & $81.38 \pm 1.06$ & $93.29 \pm 0.17$ & \textcolor{red}{$86.91 \pm 0.35$} & $87.71 \pm 0.16$ & $\mathbf{4.92}$ \\
& GrASP & $49.00 \pm 0.76$ & $59.71 \pm 0.83$ & \textcolor{red}{$60.26 \pm 0.33$} & \textcolor{red}{$61.06 \pm 0.72$} & $88.58 \pm 1.03$ & $94.52 \pm 0.24$ & \textcolor{blue}{$42.34 \pm 0.32$} & $71.64 \pm 0.65$ & \textcolor{red}{$84.28 \pm 1.02$} & $93.31 \pm 0.19$ & \textcolor{blue}{$86.80 \pm 0.56$} & $87.95 \pm 0.34$ & \textcolor{blue}{$\mathbf{3.67}$} \\
\midrule
\multicolumn{15}{c}{Results for GAT} \\
\midrule
& GAT & $46.98 \pm 0.44$ & $55.01 \pm 0.22$ & $58.11 \pm 0.56$ & $58.29 \pm 0.84$ & $89.21 \pm 0.33$ & $94.35 \pm 0.19$ & $40.98 \pm 0.48$ & $71.20 \pm 0.63$ & $80.93 \pm 0.78$ & $93.37 \pm 0.26$ & $82.30 \pm 0.45$ & $85.97 \pm 0.27$ & $\mathbf{8.42}$ \\
\midrule
\multirow{5}{*}{\rotatebox{90}{LP}} & GRACE & $44.75 \pm 1.18$ & \textcolor{violet}{$61.24 \pm 0.13$} & $58.66 \pm 0.32$ & \textcolor{red}{$61.54 \pm 0.69$} & \textcolor{blue}{$91.56 \pm 0.17$} & $94.91 \pm 0.23$ & $40.56 \pm 0.23$ & $70.22 \pm 0.58$ & \textcolor{violet}{$84.21 \pm 0.92$} & $93.08 \pm 0.21$ & $85.06 \pm 0.32$ & \textcolor{red}{$88.71 \pm 0.16$} & $\mathbf{5.25}$ \\
& BGRL & $41.87 \pm 0.68$ & $60.58 \pm 0.19$ & $56.64 \pm 0.34$ & \textcolor{violet}{$60.96 \pm 0.82$} & $91.09 \pm 0.20$ & $94.62 \pm 0.30$ & $40.43 \pm 0.38$ & \textcolor{violet}{$72.26 \pm 0.58$} & $81.73 \pm 1.01$ & $92.91 \pm 0.11$ & $83.64 \pm 0.42$ & \textcolor{violet}{$88.06 \pm 0.21$} & $\mathbf{7.17}$ \\
& GraphMAE & $45.20 \pm 0.59$ & $53.83 \pm 0.65$ & $58.26 \pm 0.20$ & $58.10 \pm 0.75$ & $90.38 \pm 0.19$ & $93.26 \pm 0.15$ & $40.75 \pm 0.29$ & $71.00 \pm 0.39$ & $79.94 \pm 1.33$ & $89.96 \pm 0.30$ & $79.82 \pm 0.35$ & $85.60 \pm 0.20$ & $\mathbf{9.50}$ \\
& MaskGAE & \textcolor{blue}{$51.05 \pm 0.41$} & \textcolor{red}{$62.16 \pm 0.16$} & $56.96 \pm 0.35$ & $57.82 \pm 1.18$ & $89.27 \pm 0.28$ & $93.38 \pm 0.25$ & $40.48 \pm 0.41$ & $69.58 \pm 0.90$ & $82.00 \pm 1.27$ & $91.71 \pm 0.22$ & \textcolor{violet}{$86.52 \pm 0.14$} & $87.35 \pm 0.12$ & $\mathbf{7.67}$ \\
& GrASP & \textcolor{red}{$51.70 \pm 0.43$} & \textcolor{blue}{$62.10 \pm 0.28$} & \textcolor{violet}{$59.30 \pm 0.30$} & $59.84 \pm 1.00$ & \textcolor{red}{$92.09 \pm 0.20$} & $94.49 \pm 0.20$ & $41.20 \pm 0.35$ & \textcolor{blue}{$72.42 \pm 0.61$} & \textcolor{red}{$84.53 \pm 0.38$} & $93.21 \pm 0.23$ & $86.51 \pm 0.18$ & $87.96 \pm 0.32$ & \textcolor{blue}{$\mathbf{3.75}$} \\
\midrule
\multirow{5}{*}{\rotatebox{90}{FT}} & GRACE & $47.05 \pm 0.63$ & $59.54 \pm 0.38$ & \textcolor{blue}{$60.92 \pm 0.31$} & \textcolor{blue}{$61.51 \pm 1.10$} & $91.08 \pm 0.26$ & \textcolor{red}{$95.07 \pm 0.25$} & \textcolor{blue}{$42.30 \pm 0.47$} & \textcolor{red}{$72.91 \pm 0.92$} & $82.40 \pm 0.77$ & \textcolor{blue}{$93.92 \pm 0.21$} & $85.72 \pm 0.41$ & $87.98 \pm 0.28$ & \textcolor{violet}{$\mathbf{3.92}$} \\
& BGRL & $47.58 \pm 0.78$ & $58.26 \pm 0.39$ & $58.21 \pm 0.22$ & $59.84 \pm 0.80$ & $91.10 \pm 0.18$ & \textcolor{blue}{$94.99 \pm 0.25$} & $41.03 \pm 0.45$ & $71.17 \pm 0.50$ & $82.80 \pm 1.08$ & \textcolor{red}{$94.09 \pm 0.16$} & $85.06 \pm 0.33$ & $88.01 \pm 0.33$ & $\mathbf{5.00}$ \\
& GraphMAE & $48.40 \pm 0.63$ & $54.73 \pm 0.70$ & $58.97 \pm 0.57$ & $56.94 \pm 1.63$ & $89.99 \pm 1.38$ & $94.78 \pm 0.39$ & \textcolor{red}{$42.94 \pm 0.35$} & $70.59 \pm 0.70$ & $82.76 \pm 0.90$ & $93.44 \pm 0.17$ & $84.00 \pm 0.61$ & $86.99 \pm 0.20$ & $\mathbf{6.75}$ \\
& MaskGAE & \textcolor{violet}{$50.24 \pm 0.60$} & $60.67 \pm 0.65$ & $59.00 \pm 0.31$ & $58.24 \pm 1.46$ & \textcolor{violet}{$91.15 \pm 0.35$} & $94.49 \pm 0.29$ & \textcolor{violet}{$42.11 \pm 0.36$} & $70.26 \pm 0.72$ & $81.82 \pm 1.22$ & $93.49 \pm 0.10$ & \textcolor{blue}{$86.54 \pm 0.37$} & $88.01 \pm 0.40$ & $\mathbf{5.00}$ \\
& GrASP & $50.18 \pm 0.71$ & $61.01 \pm 0.59$ & \textcolor{red}{$60.93 \pm 0.87$} & $59.87 \pm 0.95$ & $90.72 \pm 0.53$ & \textcolor{violet}{$94.94 \pm 0.23$} & $41.66 \pm 0.97$ & $71.90 \pm 0.56$ & \textcolor{blue}{$84.26 \pm 0.72$} & \textcolor{violet}{$93.88 \pm 0.23$} & \textcolor{red}{$87.28 \pm 0.38$} & \textcolor{blue}{$88.46 \pm 0.35$} & \textcolor{red}{$\mathbf{3.25}$} \\
\midrule
\multicolumn{15}{c}{Results for GT} \\
\midrule
& GT & $46.69 \pm 0.61$ & $48.50 \pm 6.19$ & $58.82 \pm 0.35$ & $55.58 \pm 1.24$ & $88.43 \pm 0.30$ & $94.21 \pm 0.20$ & $40.80 \pm 0.36$ & $70.80 \pm 0.44$ & $81.26 \pm 0.91$ & $92.39 \pm 0.21$ & $82.82 \pm 0.36$ & $86.30 \pm 0.19$ & $\mathbf{9.00}$ \\
\midrule
\multirow{5}{*}{\rotatebox{90}{LP}} & GRACE & $41.36 \pm 1.74$ & $60.77 \pm 0.32$ & $57.13 \pm 0.76$ & \textcolor{red}{$61.38 \pm 0.58$} & $91.48 \pm 0.23$ & $94.69 \pm 0.28$ & $40.85 \pm 0.34$ & $71.20 \pm 0.58$ & $83.12 \pm 0.70$ & $92.67 \pm 0.09$ & $85.48 \pm 0.31$ & \textcolor{red}{$89.05 \pm 0.26$} & $\mathbf{5.58}$ \\
& BGRL & $42.34 \pm 1.77$ & $60.94 \pm 0.21$ & $56.80 \pm 0.27$ & \textcolor{blue}{$60.84 \pm 0.64$} & \textcolor{blue}{$91.74 \pm 0.21$} & \textcolor{red}{$95.14 \pm 0.19$} & $40.14 \pm 0.41$ & $70.89 \pm 0.91$ & $83.20 \pm 1.42$ & $92.79 \pm 0.16$ & $84.43 \pm 0.57$ & \textcolor{blue}{$88.46 \pm 0.11$} & $\mathbf{5.67}$ \\
& GraphMAE & $47.54 \pm 0.58$ & $54.22 \pm 0.50$ & $58.88 \pm 0.52$ & $55.80 \pm 0.93$ & $90.57 \pm 0.21$ & $93.56 \pm 0.27$ & $40.48 \pm 0.52$ & $70.11 \pm 0.57$ & $80.90 \pm 1.03$ & $89.52 \pm 0.27$ & $81.63 \pm 0.45$ & $85.89 \pm 0.21$ & $\mathbf{9.17}$ \\
& MaskGAE & \textcolor{blue}{$52.03 \pm 0.43$} & \textcolor{blue}{$62.17 \pm 0.17$} & $57.19 \pm 0.51$ & $57.49 \pm 0.79$ & $89.84 \pm 0.32$ & $93.27 \pm 0.27$ & $41.19 \pm 0.39$ & $69.03 \pm 1.13$ & $80.67 \pm 0.93$ & $91.71 \pm 0.19$ & $85.70 \pm 1.12$ & $87.36 \pm 0.12$ & $\mathbf{7.42}$ \\
& GrASP & \textcolor{violet}{$51.43 \pm 0.26$} & \textcolor{red}{$63.07 \pm 0.11$} & \textcolor{violet}{$59.58 \pm 0.35$} & $60.04 \pm 1.02$ & \textcolor{red}{$92.17 \pm 0.21$} & \textcolor{blue}{$95.09 \pm 0.27$} & $41.21 \pm 0.32$ & \textcolor{red}{$72.10 \pm 0.50$} & \textcolor{red}{$84.17 \pm 0.71$} & $93.61 \pm 0.16$ & \textcolor{blue}{$86.72 \pm 0.16$} & \textcolor{violet}{$88.28 \pm 0.18$} & \textcolor{red}{$\mathbf{2.67}$} \\
\midrule
\multirow{5}{*}{\rotatebox{90}{FT}} & GRACE & $41.82 \pm 1.34$ & $59.56 \pm 0.28$ & $58.85 \pm 0.66$ & \textcolor{violet}{$60.73 \pm 0.67$} & \textcolor{violet}{$91.67 \pm 0.14$} & \textcolor{violet}{$95.00 \pm 0.27$} & \textcolor{violet}{$41.52 \pm 0.57$} & \textcolor{violet}{$71.70 \pm 0.75$} & $82.76 \pm 0.66$ & \textcolor{red}{$94.05 \pm 0.12$} & $85.67 \pm 0.74$ & $88.09 \pm 0.23$ & \textcolor{violet}{$\mathbf{4.50}$} \\
& BGRL & $43.99 \pm 0.83$ & $57.92 \pm 0.42$ & $58.85 \pm 0.39$ & $60.38 \pm 2.14$ & $91.37 \pm 0.33$ & $94.39 \pm 0.34$ & $41.23 \pm 0.50$ & $70.90 \pm 0.93$ & \textcolor{violet}{$83.22 \pm 0.58$} & \textcolor{blue}{$93.80 \pm 0.09$} & $85.22 \pm 0.47$ & $88.06 \pm 0.31$ & $\mathbf{5.33}$ \\
& GraphMAE & $48.21 \pm 1.02$ & $54.88 \pm 0.63$ & \textcolor{blue}{$60.91 \pm 0.34$} & $56.27 \pm 1.71$ & $90.44 \pm 0.69$ & $94.19 \pm 0.39$ & $40.85 \pm 0.80$ & $70.22 \pm 0.65$ & $80.24 \pm 1.23$ & $92.88 \pm 0.21$ & $84.36 \pm 0.31$ & $86.71 \pm 0.15$ & $\mathbf{7.58}$ \\
& MaskGAE & \textcolor{red}{$52.14 \pm 0.47$} & \textcolor{violet}{$61.28 \pm 0.75$} & $59.55 \pm 0.36$ & $56.21 \pm 2.36$ & $90.13 \pm 0.53$ & $93.80 \pm 0.36$ & \textcolor{red}{$42.35 \pm 0.43$} & $70.56 \pm 1.27$ & $82.23 \pm 0.55$ & $93.27 \pm 0.11$ & \textcolor{violet}{$86.54 \pm 0.43$} & $86.94 \pm 0.25$ & $\mathbf{5.58}$ \\
& GrASP & $49.25 \pm 0.30$ & $60.99 \pm 0.42$ & \textcolor{red}{$61.67 \pm 0.34$} & $60.66 \pm 0.93$ & $90.73 \pm 0.20$ & $94.60 \pm 0.27$ & \textcolor{blue}{$42.01 \pm 0.40$} & \textcolor{blue}{$71.75 \pm 0.62$} & \textcolor{blue}{$83.80 \pm 0.69$} & \textcolor{violet}{$93.71 \pm 0.13$} & \textcolor{red}{$86.84 \pm 0.40$} & $87.85 \pm 0.26$ & \textcolor{blue}{$\mathbf{3.33}$} \\
\bottomrule
\end{tabular}
}
\end{center}
\end{table*}

The results of the evaluation are presented in Table~\ref{tab:main-results}.\footnote{Extremely high values of std are due to divergence of certain experiments. For a fair comparison, we do not employ any manual restarts of those experiments.} In addition to the results on each dataset, we also report the average rank (AR) across all datasets but within a specific GNN backbone architecture (GCN, GraphSAGE, GAT or GT). From these results, we can make the following observations.

\begin{tcolorbox}[colback=gray!10, colframe=black, boxrule=1pt, arc=4pt, left=5pt, right=5pt]
\begin{observation}
Contrary to prior literature, GraphMAE and MaskGAE with linear probing regularly do not outperform a well-tuned supervised baseline.
\end{observation}
\end{tcolorbox}

\vspace{3pt}

Indeed, in the original GraphMAE and MaskGAE papers \citep{GraphMAE, MaskGAE} and subsequent studies~\citep{S2GAE, CenPre}, GraphMAE and MaskGAE were shown to outperform supervised baselines in most cases. On the contrary, our results show that, with linear probing, 
these methods often perform similarly to or worse than the supervised baseline. In particular, GraphMAE and MaskGAE have worse or comparable AR values compared to the corresponding baseline in Table~\ref{tab:main-results}. We argue that this inconsistency with prior works is due to better tuning of supervised baselines in our work.

\begin{tcolorbox}[colback=gray!10, colframe=black, boxrule=1pt, arc=4pt, left=5pt, right=5pt]
\begin{observation} 
GRACE and BGRL with linear probing mostly perform better than supervised baselines, MaskGAE, and GraphMAE.
\end{observation}
\end{tcolorbox}

\vspace{3pt}

While it is expected that GRACE and BGRL outperform the supervised baseline, it can be considered surprising that these contrastive learning methods perform better than generative approaches \mbox{GraphMAE} and MaskGAE. This is notable because generative methods have been shown to achieve better results in other domains like NLP and CV~\citep{BERT, MAE}.
To further verify the robustness of this observation, Appendix~\ref{appendix:additional-results} provides evaluation results for two additional graph SSL methods: EPAGCL~\citep{EPAGCL} and GraphMAE2~\citep{GraphMAE2}.

\begin{tcolorbox}[colback=gray!10, colframe=black, boxrule=1pt, arc=4pt, left=5pt, right=5pt]
\begin{observation}
Full finetuning can further boost the performance of SSL-pretrained models. In particular, it allows all methods to outperform the supervised baseline on average.
\end{observation}
\end{tcolorbox}

\vspace{3pt}

Despite this observation not being surprising, we want to highlight that full finetuning is often an easy way to further boost the performance of SSL-pretrained models. 
While it comes with increased computational cost, we find this cost negligible compared to the cost of pretraining.

Overall, we find it surprising that, under linear probing, both GraphMAE and MaskGAE perform worse than contrastive methods, with GraphMAE also performing worse than the supervised baseline.
The fact that they both are able to outperform the supervised baseline, when evaluated with full finetuning, suggests that MaskGAE and GraphMAE still capture some useful information that is not captured by the baseline. 
However, we hypothesize that this information is not enough. Specifically, one would expect that both graph structure and node features are beneficial for a downstream task. Yet, the MaskGAE objective focuses solely on graph structure, and the GraphMAE objective includes only feature reconstruction. We suppose that focusing on a single source of information does not allow MaskGAE and GraphMAE to capture all the information needed for the downstream task. To verify this hypothesis, in the next section, we conduct an analysis of what information is captured by different models.

\section{Analysis}\label{section:analysis}

\begin{table*}[t!]
\caption{Aggregated results of the reconstruction analysis: the number of graphs (out of 12) such that the model pretrained with the considered SSL method reconstructs the corresponding characteristic better than the supervised baseline. For each graph, we re-run the experiment 10 times with different seeds that affect the model, the features and the target. \texttt{StrucAug} stands for purely structure-based augmentations, and \texttt{FeatAug} refers to augmentations that only affect node features. }
\label{tab:synthetics}
\vspace{-8pt}
\begin{center}
\resizebox{\textwidth}{!}{
\begin{tabular}{lcccccc}
\toprule
 & \texttt{GRACE \texttt{StrucAug}} & \texttt{BGRL \texttt{StrucAug}} & \texttt{GraphMAE} & \texttt{GRACE \texttt{FeatAug}} & \texttt{BGRL \texttt{FeatAug}} & \texttt{MaskGAE} \\
\midrule
Features & \textbf{12/12} & \textbf{12/12} & \textbf{12/12} & 0/12 & 0/12 & 7/12 \\
Edges & 3/12 & 2/12 & 5/12 & \textbf{12/12} & \textbf{12/12} & \textbf{12/12} \\
\bottomrule
\end{tabular}
}
\end{center}
\end{table*}

In this section, we conduct experiments on synthetic and real data to deepen our understanding of the considered SSL methods, and in particular investigate why some of the methods perform noticeably worse than others (see Section~\ref{section:evaluation}). As mentioned above, we hypothesize that poor performance of MaskGAE and GraphMAE can be caused by the fact that these methods capture only a part of the useful signal during the pretraining phase. To support this intuition, we analyze what information about the graph structure and node features can be reconstructed from the learned embeddings of the last layer of a model.

\paragraph{Probing} We employ MLP-probing to quantify the quality of reconstruction. Specifically, we get the embeddings from the last layer of a frozen model that was either pretrained on the SSL objective or trained from scratch in a supervised manner. We use these embeddings to train an MLP to predict certain characteristics of a graph.

\paragraph{Characteristics} We are interested in whether the embeddings capture information about graph structure and node features. To characterize graph structure, we generate two sets of positive and negative samples. Positive samples are given by node pairs that are connected by an edge in the graph, while negative samples are given by node pairs that are not connected by an edge. An MLP is then trained to classify if the considered sample is negative or positive. For node features, we directly train an MLP to predict them.
Further details on the probing procedure can be found in Appendix \ref{appendix:analysis}.

\paragraph{Synthetic datasets}

To create a graph dataset, we adopt the graph structure from the real datasets described in Section~\ref{section:evaluation}. This is done to obtain realistic and diverse graph structures instead of relying on some random graph generator. To create node features, we first generate a sample from the 16-dimensional standard normal distribution in each node independently of other nodes. We then pass them through a random MLP with the same output dimension to create non-trivial correlations between features. Finally, we introduce correlation between features of neighboring nodes by defining $X_{\text{final}} = \frac{1}{\sqrt{2}} \left( X + D^{-1/2} A X \right)$, where $A$ is the adjacency matrix, $D$ is the degree matrix, and $X$ is the matrix of node features.

The task being solved is node regression, and the target for each node is constructed as follows:
\[
\text{target} = \text{target}_{\text{feat}} + \text{target}_{\text{struc}} + \text{target}_{\text{NFA}} + \varepsilon .
\]
Here, the $\text{target}_{\text{feat}}$ component depends solely on the node features and is obtained by applying a randomly initialized MLP to these features. The $\text{target}_{\text{struc}}$ component depends only on the graph structure. Namely, inspired by \citet{PEARL}, we fix a random GNN with input and output dimensions equal to one, apply it to random inputs multiple times, and take the mean of the outputs as a target. To make the prediction task more suitable for GNNs, we also add the $\text{target}_{\text{NFA}}$ term, which depends on the features of the node neighbors. Specifically, in each node for each feature we compute its mean over the neighboring nodes and apply an MLP to these mean values, similar to the way it is done for the $\text{target}_{\text{feat}}$ component. We call this term $\text{target}_{\text{NFA}}$ since it is inspired by the neighborhood feature aggregation (NFA) technique from~\citet{GraphLand}. 
We normalize all components by subtracting their means and dividing by their standard deviations to ensure that the different components have the same scale.
Finally, $\varepsilon$ represents the noise: it is an i.i.d.~sample from the standard normal distribution. 

\paragraph{Models} For this experiment, we selected GT as the GNN backbone for both the supervised baseline and the SSL methods. Unlike the experiments in Section~\ref{section:evaluation}, we used fixed hyperparameters instead of optimizing them. Importantly, the model and learning hyperparameters were shared between the supervised baseline and SSL methods, ensuring a fair comparison. We used the same SSL methods as in Section~\ref{section:evaluation} but made an important modification to the contrastive methods. Recall that in their default implementation, these methods utilize both feature and structure augmentations.
We found that different augmentation strengths can significantly affect the final results. Therefore, we decomposed their augmentations into purely structural and purely feature-based versions. The resulting methods are identified by the suffixes \texttt{StrucAug} and \texttt{FeatAug}, respectively.

\begin{table*}[t!]
\caption{
Downstream metrics of GRACE with different augmentation types on real-world datasets. All methods use a GT backbone, and SSL methods are evaluated via linear probing.
}
\label{tab:decoupled-contrastive}
\vspace{-8pt}
\begin{center}
\resizebox{\textwidth}{!}{
\begin{tabular}{lccccccccccccc}
\toprule
& \texttt{artnet-exp} & \texttt{artnet-views} & \texttt{city-roads-M} & \texttt{tolokers-2} & \texttt{computers} & \texttt{photo} & \texttt{ratings} & \texttt{citeseer} & \texttt{cora} & \texttt{facebook} & \texttt{lastfm-asia} & \texttt{pubmed} & \textbf{AR} \\
\midrule
GT & \textcolor{red}{$46.69 \pm 0.61$} & $48.50 \pm 6.19$ & \textcolor{red}{$58.82 \pm 0.35$} & \textcolor{violet}{$55.58 \pm 1.24$} & \textcolor{blue}{$88.43 \pm 0.30$} & \textcolor{blue}{$94.21 \pm 0.20$} & \textcolor{blue}{$40.80 \pm 0.36$} & \textcolor{blue}{$70.80 \pm 0.44$} & \textcolor{violet}{$81.26 \pm 0.91$} & \textcolor{blue}{$92.39 \pm 0.21$} & \textcolor{blue}{$82.82 \pm 0.36$} & \textcolor{blue}{$86.30 \pm 0.19$} & \textcolor{blue}{$\mathbf{2.17}$} \\
\midrule
GRACE & \textcolor{violet}{$41.36 \pm 1.74$} & \textcolor{red}{$60.77 \pm 0.32$} & \textcolor{violet}{$57.13 \pm 0.76$} & \textcolor{red}{$61.38 \pm 0.58$} & \textcolor{red}{$91.48 \pm 0.23$} & \textcolor{red}{$94.69 \pm 0.28$} & \textcolor{red}{$40.85 \pm 0.34$} & \textcolor{red}{$71.20 \pm 0.58$} & \textcolor{red}{$83.12 \pm 0.70$} & \textcolor{red}{$92.67 \pm 0.09$} & \textcolor{red}{$85.48 \pm 0.31$} & \textcolor{red}{$89.05 \pm 0.26$} & \textcolor{red}{$\mathbf{1.33}$} \\
GRACE \texttt{FeatAug} & $40.36 \pm 0.61$ & \textcolor{blue}{$58.92 \pm 0.15$} & \textcolor{blue}{$57.60 \pm 0.25$} & $55.36 \pm 1.03$ & $87.74 \pm 0.38$ & $92.70 \pm 0.38$ & $38.06 \pm 0.19$ & \textcolor{violet}{$70.29 \pm 0.62$} & \textcolor{blue}{$81.93 \pm 0.81$} & \textcolor{violet}{$89.75 \pm 0.23$} & \textcolor{violet}{$80.79 \pm 0.28$} & \textcolor{violet}{$85.53 \pm 0.32$} & \textcolor{violet}{$\mathbf{3.17}$} \\
GRACE \texttt{StrucAug} & \textcolor{blue}{$41.87 \pm 0.56$} & \textcolor{violet}{$55.54 \pm 0.27$} & $55.75 \pm 0.38$ & \textcolor{blue}{$59.03 \pm 0.44$} & \textcolor{violet}{$88.13 \pm 0.64$} & \textcolor{violet}{$93.23 \pm 0.30$} & \textcolor{violet}{$39.63 \pm 0.50$} & $68.45 \pm 1.09$ & $78.29 \pm 1.90$ & $89.46 \pm 0.28$ & $78.47 \pm 0.91$ & $84.09 \pm 0.36$ & $\mathbf{3.33}$ \\
\bottomrule
\end{tabular}
}
\end{center}
\end{table*}

\paragraph{Results} The aggregated results of our reconstruction analysis on synthetic data are shown in Table~\ref{tab:synthetics}; the full table with individual datasets can be found in Appendix~\ref{appendix:analysis}. From these results, we can make the following observations.

\begin{tcolorbox}[colback=gray!10, colframe=black, boxrule=1pt, arc=4pt, left=5pt, right=5pt]
\begin{observation}
MaskGAE and GraphMAE primarily capture information about a single component, either graph structure or node features. 
\end{observation}
\end{tcolorbox}

\vspace{3pt}

This observation is rather expected, as the GraphMAE objective is feature reconstruction, and the MaskGAE objective is to reconstruct masked edges and predict node degrees. Thus, these methods mostly capture the information about the characteristic they learn to reconstruct.

\begin{tcolorbox}[colback=gray!10, colframe=black, boxrule=1pt, arc=4pt, left=5pt, right=5pt]
\begin{observation}
GRACE and BGRL with structure augmentations capture information about node features, while feature augmentations lead to improved structure reconstruction.
\end{observation}
\end{tcolorbox}

\vspace{3pt}

This observation is less obvious, but still rather natural. Indeed, if a certain characteristic is noisy, meaning that it changes across different augmented views, it is natural to expect that the model will use other characteristics to perform contrasting. However, it is important to mention that in our implementation, contrastive methods can have different configurations of augmentation strengths, allowing them to focus on feature augmentations, structure augmentations, or combine them with different proportions. Therefore, we argue that GRACE and BGRL with different hyperparameter configurations can adaptively capture information about graph structure and node features.

The above observations can explain why MaskGAE and GraphMAE have worse performance compared to BGRL and GRACE. To further support this explanation, we conduct additional experiments by considering GRACE with either only structural or only feature augmentations on the real datasets. The results are presented in Table \ref{tab:decoupled-contrastive}, and can be summarized as follows.

\begin{tcolorbox}[colback=gray!10, colframe=black, boxrule=1pt, arc=4pt, left=5pt, right=5pt]
\begin{observation}
Under linear probing, GRACE with either purely structure-based or feature-based augmentations performs worse than both the supervised baseline and the implementation with combined augmentations.
\end{observation}
\end{tcolorbox}

\section{Capturing structure and feature signals}

\begin{figure*}[t]
    \centering
    \includegraphics[width=1.0\linewidth]{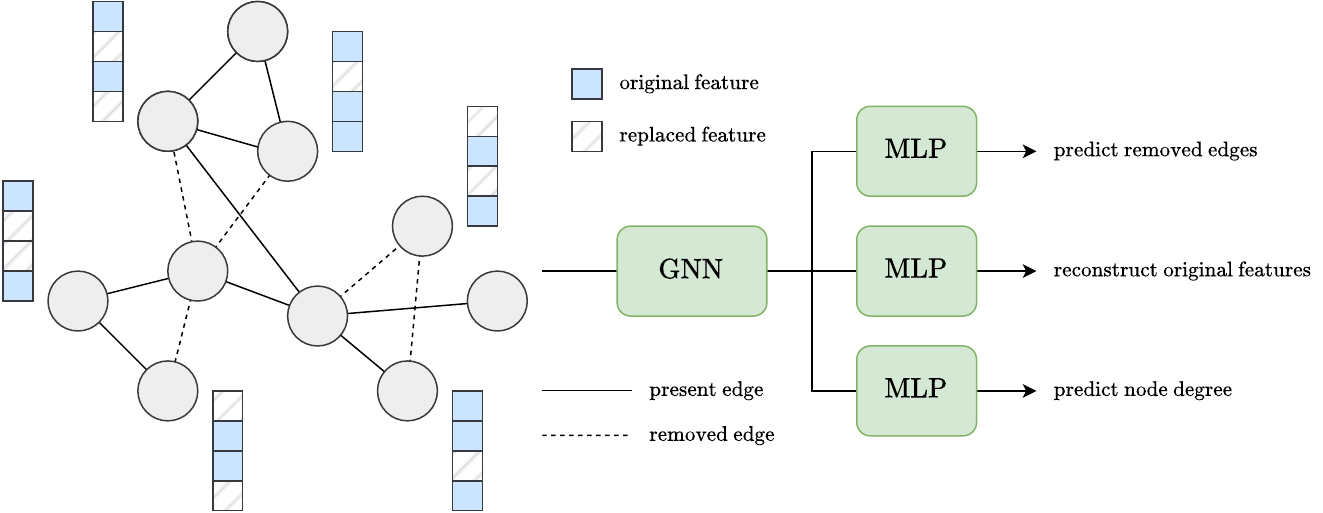}
\vspace{3pt}
    \caption{The proposed GrASP method.}
    \label{fig:grasp}
    \vspace{5pt}
\end{figure*}

Based on the observations discussed above, we conclude that the performance of different models, especially under linear probing, is closely related to the information they capture, and both graph structure and node features are necessary to achieve good performance on downstream tasks. Therefore, we propose the following recommendation for developing graph SSL methods.

\begin{tcolorbox}[colback=gray!10, colframe=black, boxrule=1pt, arc=4pt, left=5pt, right=5pt]
\begin{recommendation}
Graph self-supervised learning objectives should be designed to capture both graph structure and node feature signals.
\end{recommendation}
\end{tcolorbox}

\vspace{3pt}

To verify the effectiveness of such an approach, we first consider a method that directly combines structure-based and feature-based generative methods, namely, MaskGAE and GraphMAE. We call this method GrASP$_{\text{naive}}$: \underline{Gr}aph \underline{A}ttribute and \underline{S}tructure \underline{P}rediction, where `naive' means that we simply employ the sum of MaskGAE and GraphMAE losses with potentially different coefficients, while preserving all their initial design choices. 

In order to simplify GrASP$_{\text{naive}}$ and further improve its performance, we also propose GrASP, which introduces two modifications to GrASP$_{\text{naive}}$:
\vspace{-6pt}
\begin{itemize}[leftmargin=20pt]
\setlength\itemsep{1pt}
\item \texttt{StrucMod}: For the structure-based component given by MaskGAE, we change Path-wise masking to Edge-wise masking, as Edge-wise masking has fewer hyperparameters and is overall simpler.
\item \texttt{FeatMod}: For the feature-based component, we replace GraphMAE’s feature reconstruction objective with a simpler objective that has a single hyperparameter. GraphMAE uses multiple hyperparameters, a GNN decoder, a re-masking procedure, and a scaled cosine error loss. Our method samples feature entries uniformly at random across all nodes and features, replaces the selected entries with randomly chosen unmasked values from the same column, and trains the model to reconstruct the original values of all features at all nodes using an MLP decoder and an MSE loss.
\end{itemize}

The proposed framework is illustrated in Figure \ref{fig:grasp} and operates as follows. First, it randomly masks some edges and node features. Then, both graph structure and node features are jointly processed by a GNN encoder. Finally, representations from the last GNN layer are used in three MLP decoders: the first one reconstructs masked edges, the second one reconstructs the original features, while the third one  predicts node degrees. We refer to Appendix \ref{appendix:complexity} for the discussion of computational complexity. Table \ref{tab:grasp-ablation} presents the ablation results for the modifications described above. The results show that the simplification of the structure-based component does not lead to performance degradation, and sometimes even improves the performance. In turn, the modification to the feature-based component not only allows us to simplify the method, but also improves performance. Moreover, all four GrASP variations, including GrASP$_{\text{naive}}$, outperform both MaskGAE and GraphMAE.

Finally, we compare the proposed GrASP method with the other graph SSL methods, with the results presented in Table \ref{tab:main-results}. Despite being surprisingly simple, GrASP achieves the best average rank across datasets for each of the four GNN backbones.

\begin{table*}[t!]
\caption{Ablation results for modifications introduced in GrASP compared to GrASP$_{\text{naive}}$. \texttt{StrucMod} and \texttt{FeatMod} stand for modifications to the structure-based and feature-based components, respectively. GrASP is GrASP$_{\text{naive}}$ with both modifications applied simultaneously.
SSL methods are evaluated via linear probing.
}
\label{tab:grasp-ablation}
\vspace{-8pt}
\begin{center}
\resizebox{\textwidth}{!}{
\begin{tabular}{lccccccccccccc}
\toprule
& \texttt{artnet-exp} & \texttt{artnet-views} & \texttt{city-roads-M} & \texttt{tolokers-2} & \texttt{computers} & \texttt{photo} & \texttt{ratings} & \texttt{citeseer} & \texttt{cora} & \texttt{facebook} & \texttt{lastfm-asia} & \texttt{pubmed} & \textbf{AR} \\
\midrule
GT & $46.69 \pm 0.61$ & $48.50 \pm 6.19$ & \textcolor{violet}{$58.82 \pm 0.35$} & $55.58 \pm 1.24$ & $88.43 \pm 0.30$ & $94.21 \pm 0.20$ & $40.80 \pm 0.36$ & $70.80 \pm 0.44$ & $81.26 \pm 0.91$ & \textcolor{violet}{$92.39 \pm 0.21$} & $82.82 \pm 0.36$ & $86.30 \pm 0.19$ & $\mathbf{5.50}$ \\
\midrule
GraphMAE & $47.54 \pm 0.58$ & $54.22 \pm 0.50$ & \textcolor{blue}{$58.88 \pm 0.52$} & $55.80 \pm 0.93$ & $90.57 \pm 0.21$ & $93.56 \pm 0.27$ & $40.48 \pm 0.52$ & $70.11 \pm 0.57$ & $80.90 \pm 1.03$ & $89.52 \pm 0.27$ & $81.63 \pm 0.45$ & $85.89 \pm 0.21$ & $\mathbf{5.92}$ \\
MaskGAE & \textcolor{red}{$52.03 \pm 0.43$} & \textcolor{blue}{$62.17 \pm 0.17$} & $57.19 \pm 0.51$ & $57.49 \pm 0.79$ & $89.84 \pm 0.32$ & $93.27 \pm 0.27$ & $41.19 \pm 0.39$ & $69.03 \pm 1.13$ & $80.67 \pm 0.93$ & $91.71 \pm 0.19$ & $85.70 \pm 1.12$ & \textcolor{violet}{$87.36 \pm 0.12$} & $\mathbf{5.00}$ \\
GrASP$_{\text{naive}}$ & $50.50 \pm 0.36$ & $60.78 \pm 0.15$ & $58.31 \pm 0.47$ & $57.12 \pm 0.84$ & $90.92 \pm 0.15$ & $94.03 \pm 0.23$ & \textcolor{blue}{$41.96 \pm 0.34$} & \textcolor{violet}{$71.70 \pm 0.27$} & $82.06 \pm 0.71$ & $92.32 \pm 0.19$ & \textcolor{blue}{$86.80 \pm 0.27$} & $86.74 \pm 0.20$ & $\mathbf{3.83}$ \\
GrASP$_{\text{naive}} $\,\,$ \texttt{FeatMod}$ & $48.78 \pm 0.30$ & \textcolor{violet}{$61.28 \pm 0.16$} & $58.69 \pm 1.03$ & \textcolor{violet}{$58.70 \pm 0.86$} & \textcolor{violet}{$91.03 \pm 0.24$} & \textcolor{blue}{$94.31 \pm 0.12$} & \textcolor{violet}{$41.78 \pm 0.45$} & \textcolor{red}{$72.92 \pm 0.45$} & \textcolor{red}{$84.94 \pm 0.49$} & \textcolor{blue}{$93.39 \pm 0.08$} & \textcolor{red}{$86.82 \pm 0.20$} & \textcolor{blue}{$88.01 \pm 0.28$} & \textcolor{blue}{$\mathbf{2.50}$} \\
GrASP$_{\text{naive}} $\,\,$ \texttt{StrucMod}$ & \textcolor{blue}{$51.62 \pm 0.40$} & $60.69 \pm 1.09$ & $57.91 \pm 0.32$ & \textcolor{blue}{$59.14 \pm 0.75$} & \textcolor{blue}{$91.31 \pm 0.11$} & \textcolor{violet}{$94.23 \pm 0.19$} & \textcolor{red}{$42.04 \pm 0.32$} & $71.59 \pm 0.38$ & \textcolor{violet}{$83.29 \pm 0.87$} & $91.89 \pm 0.20$ & $86.53 \pm 0.23$ & $86.65 \pm 0.25$ & \textcolor{violet}{$\mathbf{3.50}$} \\
GrASP & \textcolor{violet}{$51.43 \pm 0.26$} & \textcolor{red}{$63.07 \pm 0.11$} & \textcolor{red}{$59.58 \pm 0.35$} & \textcolor{red}{$60.04 \pm 1.02$} & \textcolor{red}{$92.17 \pm 0.21$} & \textcolor{red}{$95.09 \pm 0.27$} & $41.21 \pm 0.32$ & \textcolor{blue}{$72.10 \pm 0.50$} & \textcolor{blue}{$84.17 \pm 0.71$} & \textcolor{red}{$93.61 \pm 0.16$} & \textcolor{violet}{$86.72 \pm 0.16$} & \textcolor{red}{$88.28 \pm 0.18$} & \textcolor{red}{$\mathbf{1.75}$} \\
\bottomrule
\end{tabular}
}
\end{center}
\end{table*}

\section{Limitations and future work}\label{sec:limitations}

Our work has several noteworthy limitations, which we discuss below.

First, we deliberately focus on node-level tasks in a transductive setting. This choice allows us to conduct a controlled evaluation with shared splits, architectures, and tuning protocols, but the resulting conclusions may not directly generalize to inductive learning, graph- or edge-level prediction, temporal or dynamic graphs.
In particular, we believe graph-level tasks are an important setting for evaluating graph self-supervised learning, but warrant a separate study. Molecular property prediction is a prominent example: many self-supervised methods exploit chemical domain knowledge, and comparisons with methods relying only on generic graph representations must account for these differences in available information and inductive biases. We therefore leave graph-level evaluation outside the scope of this work.

Second, we intentionally restrict our comparison to a small set of representative methods from the contrastive and generative families. This enables careful tuning and controlled implementation, but our results should not be interpreted as a comprehensive ranking of all graph SSL methods.

Finally, our work is purely empirical. Our synthetic and real-data analyses suggest that capturing both structural and feature information is associated with better performance in graph SSL. However, these findings are correlational and do not establish a causal relationship. They also do not provide a theoretical explanation of the observed patterns. Developing such a theory and studying the causal mechanisms behind these patterns are important directions for future work.

\section{Conclusion}\label{section:conclusion}

In this work, we provide a thorough evaluation of representative graph self-supervised learning methods in a unified setup with a focus on node-level tasks. We carefully tune both the supervised baselines and the graph SSL methods by employing architectural enhancements and a thorough hyperparameter optimization procedure. Our evaluation reveals that, under linear probing, representative generative methods MaskGAE and GraphMAE regularly perform worse than both the supervised baseline and representative contrastive approaches. We hypothesize that this is due to the fact that MaskGAE and GraphMAE focus on a single source of information, either graph structure or node features, while contrastive methods BGRL and GRACE are able to capture signals from both sources. We support this hypothesis by conducting analysis on both synthetic and real-world data. Based on our insights, we propose a very simple yet often overlooked recommendation: graph self-supervised learning methods should be designed so that they are able to capture information from both graph structure and node features. We demonstrate the effectiveness of this recommendation by proposing GrASP (\underline{Gr}aph \underline{A}ttribute and \underline{S}tructure \underline{P}rediction), a simple generative method that outperforms all other considered approaches and can be considered as a strong baseline in future studies.


\bibliographystyle{unsrtnat}
\bibliography{references}


\newpage
\appendix

\section{Evaluation details}\label{appendix:evaluation}

\paragraph{Supervised baselines} As mentioned in Section~\ref{section:evaluation}, our GNN models are augmented with residual connections, layer normalization, and dropout. They also use a two-layer MLP instead of just a linear layer after each neighborhood aggregation layer and separate ego- and neighbor-embeddings during aggregation. Overall, one layer of GCN, GraphSAGE or GAT can be described as follows:
\begin{align*}
X^{(L+1)} &= X^{(L)} + \text{MLP}([\text{LN}(X^{(L)}), \text{Conv} (\text{LN}(X^{(L)}))]) ,
\end{align*}
where $X^{(L)}$ corresponds to activations at the $L$-th layer, $A$ is the adjacency matrix, $D$ is the degree matrix, $[\cdot, \cdot]$ denotes concatenation, MLP is a two-layer MLP with dropout and $\text{Conv}$ represents GCN ($D^{-1/2} A D^{-1/2}$), GraphSAGE ($D^{-1} A$) or GAT convolution. For GT it is almost the same with the only exception that we employ residual connections both in convolution and in MLP modules:
\begin{align*}
y^{(L)} &= x^{(L)} + \text{Linear}([\text{LN}(x^{(L)}), \text{MultiHeadAttn}(\text{LN}(x^{(L)}))]) ,\\
x^{(L+1)} &= y^{(L)} + \text{MLP}(\text{LN}(y^{(L)})) .
\end{align*}
We use ReLU activation in all models. In GAT and GT, we fix the number of heads to 4. For optimization, we employ Adam \citep{kingma2014adam}. We use $2{,}500$ steps with early stopping based on the validation metric for learning supervised baselines and finetuning SSL-pretrained models. Pretraining is conducted for $25{,}000$ steps with early stopping based on the validation metric computed via linear probing every 100 steps. When finetuning SSL-pretrained models, we use separate learning rates for pretraining and finetuning.

\paragraph{SSL methods} We introduce a minor modification to GRACE in order to scale it to larger graphs. Namely, we learn it in a batched manner: at each iteration, we apply the GNN encoder to the whole graph to obtain node representations, but after that, we randomly split all nodes into batches and compute the GRACE loss in each batch independently. In all experiments, we fix the batch size to 2048.
For MaskGAE, we employ its MaskGAE$_{\text{path}}$ variant, as it was shown to have better performance.
For GraphMAE, we use a single GraphSAGE layer as the decoder for all GNN backbones. This GraphSAGE layer employs an MLP instead of a linear layer, but does not employ dropout, normalization, or residual connections and does not separate ego- and neighbor-embeddings.

\paragraph{Evaluation} For linear probing, we use the sklearn implementation \citep{sklearn_api}. We select the regularization parameter from $\{2^{-10}, 2^{-9}, \ldots, 2^{10}\}$ via 5-fold cross-validation on the train part.

\paragraph{Hyperparameters} We show the full hyperparameter search spaces in Table~\ref{table:space_hyperparms}. Optimal hyperparameter configurations for both the supervised baselines and the considered graph self-supervised learning methods are available in the repository with code.

\paragraph{Computational resources} Each individual experiment with a fixed method and dataset was conducted on a single Tesla A100 80GB GPU. We used an internal cluster to conduct multiple experiments in parallel. The longest experiment took about $162$ hours to complete, and overall reproduction of the main experiments requires about $24{,}000$ GPU-hours.

\paragraph{Licenses} We were unable to find licenses for the \texttt{cora}, \texttt{citeseer}, \texttt{pubmed}, \texttt{amazon-photo} and \texttt{amazon-computers} datasets. However, we cite the original papers, where these datasets were introduced. To the best of our knowledge, the \texttt{lastfm-asia} and \texttt{amazon-ratings} datasets are under an MIT license, the \texttt{facebook} dataset is under GNU license, while the \texttt{artnet-exp}, \texttt{artnet-views}, \texttt{city-roads-M} and \texttt{tolokers-2} datasets are under Apache 2.0 license. The GRACE and BGRL methods are under Apache 2.0 license, and the GraphMAE and GraphMAE2 methods are under MIT license. For the MaskGAE and EPAGCL methods, we were unable to find their licenses.

\section{Analysis details}\label{appendix:analysis}

\paragraph{Implementation details}

Let us describe the experimental setup that we use in Section~\ref{section:analysis}. We use the Graph Transformer~(GT)~\citep{shi2021masked} architecture as the GNN backbone. We use all architectural improvements from Section \ref{section:evaluation}, but do not tune any hyperparameters at all. Importantly, the architectural hyperparameters are shared between the baseline and the SSL-pretrained models, so we get a fair comparison of the reconstruction quality. 

For reconstruction, we employ a two-layer MLP with the hidden dimension equal to the doubled dimension of the input. For example, to reconstruct features, we train an MLP with the following (input, hidden, output) layer sizes: $(\text{feat\_dim}, 2 \cdot \text{feat\_dim}, \text{feat\_dim})$. In case of edge prediction, all dimensions except output are the same, while the output dimension equals one. When training an MLP to reconstruct characteristics, we employ 3-fold cross-validation. We report ROC-AUC for edge reconstruction and $R^2$ for feature reconstruction.

In order to have more reliable results, we re-evaluate all our models with different random seeds 10 times and report mean and standard deviation over these re-evaluations. Importantly, unlike Section~\ref{section:evaluation}, we generate a new split and a set of features and targets for each random seed. However, the split, features, and targets depend only on the random seed, not on the method under consideration, ensuring a fair comparison. Similarly to Section~\ref{section:evaluation}, we employ stratified random 10\%/10\%/80\% train/validation/test splits. For the regression tasks on synthetic data, we split the target values into four bins, and use these bins for stratification.

\paragraph{Full results}

Table \ref{tab:full-synthetics} provides full results of the reconstruction analysis.

\begin{table*}[t!]
\caption{Full results of reconstruction quality analysis. For feature reconstruction, we report $R^2$, and for edge reconstruction we report ROC-AUC.}
\label{tab:full-synthetics}
\vspace{-8pt}
\begin{center}
\resizebox{\textwidth}{!}{
\begin{tabular}{lcccccccccccc}
\toprule
 & \texttt{artnet-exp} & \texttt{artnet-views} & \texttt{city-roads-M} & \texttt{tolokers-2} & \texttt{computers} & \texttt{photo} & \texttt{ratings} & \texttt{citeseer} & \texttt{cora} & \texttt{facebook} & \texttt{lastfm-asia} & \texttt{pubmed} \\
\midrule
\multicolumn{13}{c}{features} \\
\midrule
GT & $93.48 \pm 0.14$ & $93.48 \pm 0.14$ & $93.74 \pm 0.19$ & $92.33 \pm 0.33$ & $92.47 \pm 0.34$ & $91.97 \pm 0.50$ & $93.31 \pm 0.25$ & $91.35 \pm 0.65$ & $90.96 \pm 0.48$ & $92.89 \pm 0.27$ & $92.04 \pm 0.33$ & $92.94 \pm 0.34$ \\
GRACE \texttt{FeatAug} & $84.26 \pm 0.86$ & $84.31 \pm 0.85$ & $87.04 \pm 1.11$ & $82.50 \pm 0.74$ & $85.52 \pm 0.82$ & $85.76 \pm 0.63$ & $86.51 \pm 1.06$ & $88.46 \pm 0.54$ & $86.94 \pm 0.65$ & $85.46 \pm 0.69$ & $85.65 \pm 0.78$ & $85.70 \pm 0.80$ \\
GRACE \texttt{StrucAug} & $97.00 \pm 0.17$ & $96.96 \pm 0.19$ & $96.95 \pm 0.18$ & $96.24 \pm 0.12$ & $96.69 \pm 0.27$ & $96.30 \pm 0.23$ & $96.83 \pm 0.16$ & $96.07 \pm 0.19$ & $96.05 \pm 0.20$ & $96.76 \pm 0.17$ & $96.58 \pm 0.18$ & $96.84 \pm 0.17$ \\
BGRL \texttt{FeatAug} & $87.15 \pm 0.63$ & $87.08 \pm 0.64$ & $87.51 \pm 0.58$ & $88.76 \pm 0.63$ & $88.95 \pm 0.62$ & $88.22 \pm 0.42$ & $87.37 \pm 0.69$ & $85.97 \pm 0.48$ & $85.66 \pm 0.49$ & $87.55 \pm 0.55$ & $86.72 \pm 0.47$ & $86.95 \pm 0.57$ \\
BGRL \texttt{StrucAug} & $96.24 \pm 0.16$ & $96.18 \pm 0.15$ & $96.28 \pm 0.18$ & $95.94 \pm 0.20$ & $95.92 \pm 0.24$ & $95.87 \pm 0.20$ & $96.10 \pm 0.18$ & $96.14 \pm 0.14$ & $96.13 \pm 0.14$ & $96.12 \pm 0.20$ & $96.09 \pm 0.20$ & $96.22 \pm 0.18$ \\
GraphMAE & $94.44 \pm 0.31$ & $94.41 \pm 0.34$ & $94.52 \pm 0.14$ & $93.69 \pm 0.24$ & $94.10 \pm 0.19$ & $93.83 \pm 0.20$ & $94.58 \pm 0.22$ & $94.54 \pm 0.12$ & $94.11 \pm 0.25$ & $94.30 \pm 0.15$ & $93.99 \pm 0.20$ & $94.50 \pm 0.19$ \\
MaskGAE & $94.37 \pm 0.57$ & $94.32 \pm 0.69$ & $94.02 \pm 0.20$ & $87.52 \pm 0.45$ & $89.08 \pm 0.32$ & $90.16 \pm 0.28$ & $92.56 \pm 0.16$ & $94.97 \pm 0.15$ & $94.79 \pm 0.16$ & $92.11 \pm 0.29$ & $93.89 \pm 0.16$ & $94.11 \pm 0.09$ \\
\midrule
\multicolumn{13}{c}{edges} \\
\midrule
GT & $91.93 \pm 0.80$ & $91.91 \pm 0.73$ & $93.55 \pm 0.57$ & $85.20 \pm 1.71$ & $80.80 \pm 1.38$ & $82.68 \pm 2.39$ & $93.47 \pm 0.69$ & $95.62 \pm 0.75$ & $92.94 \pm 0.92$ & $89.79 \pm 1.09$ & $91.25 \pm 0.85$ & $93.04 \pm 0.73$ \\
GRACE \texttt{FeatAug} & $97.15 \pm 0.23$ & $97.14 \pm 0.20$ & $97.11 \pm 0.27$ & $96.62 \pm 0.16$ & $96.38 \pm 0.39$ & $97.03 \pm 0.41$ & $97.56 \pm 0.34$ & $98.31 \pm 0.18$ & $96.95 \pm 0.28$ & $97.64 \pm 0.30$ & $97.65 \pm 0.30$ & $98.06 \pm 0.27$ \\
GRACE \texttt{StrucAug} & $72.29 \pm 0.51$ & $72.31 \pm 0.51$ & $91.17 \pm 0.36$ & $85.25 \pm 1.35$ & $81.44 \pm 4.89$ & $88.34 \pm 0.89$ & $91.63 \pm 0.41$ & $93.99 \pm 0.52$ & $91.49 \pm 0.35$ & $81.26 \pm 0.53$ & $84.70 \pm 0.43$ & $85.44 \pm 0.34$ \\
BGRL \texttt{FeatAug} & $95.40 \pm 0.07$ & $95.45 \pm 0.10$ & $96.53 \pm 0.34$ & $93.79 \pm 0.49$ & $91.55 \pm 0.80$ & $94.17 \pm 0.54$ & $96.98 \pm 0.27$ & $97.74 \pm 0.38$ & $96.28 \pm 0.27$ & $95.06 \pm 0.30$ & $95.55 \pm 0.30$ & $96.45 \pm 0.12$ \\
BGRL \texttt{StrucAug} & $77.21 \pm 3.02$ & $77.13 \pm 3.20$ & $91.50 \pm 0.24$ & $80.22 \pm 2.00$ & $79.71 \pm 1.67$ & $84.65 \pm 1.19$ & $93.80 \pm 0.28$ & $94.44 \pm 0.50$ & $91.80 \pm 0.30$ & $84.74 \pm 0.64$ & $85.71 \pm 0.68$ & $85.67 \pm 0.36$ \\
GraphMAE & $92.47 \pm 0.36$ & $92.45 \pm 0.41$ & $89.96 \pm 0.66$ & $83.16 \pm 0.92$ & $83.51 \pm 0.76$ & $83.85 \pm 0.68$ & $91.74 \pm 0.51$ & $95.43 \pm 0.38$ & $92.79 \pm 0.37$ & $90.66 \pm 0.44$ & $90.45 \pm 0.48$ & $91.71 \pm 0.45$ \\
MaskGAE & $99.72 \pm 0.06$ & $99.73 \pm 0.08$ & $100.00 \pm 0.00$ & $99.14 \pm 0.03$ & $99.68 \pm 0.02$ & $99.76 \pm 0.02$ & $99.99 \pm 0.00$ & $99.86 \pm 0.03$ & $99.84 \pm 0.03$ & $99.95 \pm 0.01$ & $99.87 \pm 0.02$ & $99.95 \pm 0.01$ \\
\bottomrule
\end{tabular}
}
\end{center}
\end{table*}

\section{Computational complexity of GrASP}
\label{appendix:complexity}

In this section, we elaborate on time and memory complexity of the proposed GrASP method. Let $H$ denote the hidden dimension, $F$ the number of input features, $E$ the total number of edges, $N$ the number of nodes, and $E_\text{pos}$ the number of positive sampled edges. Then, the time complexity for the decoders is $O(NH^2 + NFH + H^2 E_\text{pos})$, and the memory requirements are $O(NH + NF + H E_\text{pos})$. Overall, GrASP has negligible overhead in terms of time or memory complexity compared to supervised GNN training, as the only extra computations come from the decoders, which are simple MLPs in the case of GrASP (unlike, for example, GraphMAE, which uses a GNN as a decoder). The only exception here is the $O(H E_\text{pos})$ memory requirement for the decoder, which comes from the fact that we apply the MLP-decoder to all sampled edges. For large dense graphs, this term can lead to an OOM if we sample a fixed ratio of edges. But this can be easily avoided by simply clipping the maximal number of sampled edges, and moreover, this problem is not specific to GrASP and is also relevant to, for example, $\text{MaskGAE}_{\text{edge}}$.

\section{Additional results}\label{appendix:additional-results}

\begin{table*}[t!]
\caption{
Extended evaluation of graph SSL methods, with EPAGCL and GraphMAE2 included in the comparison. For all methods, we employ linear probing as an adaptation strategy and use GCN as the backbone.
}
\label{tab:extended-eval}
\vspace{-8pt}
\begin{center}
\resizebox{\textwidth}{!}{
\begin{tabular}{lccccccccccccc}
\toprule
 & \texttt{artnet-exp} & \texttt{artnet-views} & \texttt{city-roads-M} & \texttt{tolokers-2} & \texttt{computers} & \texttt{photo} & \texttt{ratings} & \texttt{citeseer} & \texttt{cora} & \texttt{facebook} & \texttt{lastfm-asia} & \texttt{pubmed} & \textbf{AR} \\
\midrule
GRACE & \textcolor{violet}{$46.41 \pm 0.31$} & $61.60 \pm 0.13$ & $57.99 \pm 0.46$ & $58.33 \pm 1.55$ & \textcolor{violet}{$91.07 \pm 0.19$} & \textcolor{violet}{$94.58 \pm 0.19$} & \textcolor{violet}{$40.63 \pm 0.23$} & \textcolor{blue}{$72.28 \pm 0.54$} & $82.06 \pm 0.37$ & \textcolor{blue}{$92.56 \pm 0.23$} & \textcolor{violet}{$84.52 \pm 0.49$} & \textcolor{red}{$88.70 \pm 0.14$} & \textcolor{blue}{$\mathbf{3.00}$} \\
BGRL & $43.66 \pm 1.08$ & \textcolor{violet}{$61.66 \pm 0.22$} & $57.34 \pm 0.45$ & \textcolor{blue}{$58.95 \pm 2.13$} & \textcolor{blue}{$91.27 \pm 0.22$} & \textcolor{violet}{$94.58 \pm 0.27$} & $39.20 \pm 0.35$ & $70.74 \pm 0.96$ & \textcolor{violet}{$82.47 \pm 0.92$} & \textcolor{violet}{$91.78 \pm 0.28$} & $82.56 \pm 0.50$ & $87.91 \pm 0.30$ & \textcolor{violet}{$\mathbf{4.00}$} \\
EPAGCL & $43.39 \pm 1.77$ & $60.54 \pm 0.13$ & \textcolor{violet}{$58.22 \pm 0.28$} & $57.66 \pm 0.87$ & $90.84 \pm 0.20$ & \textcolor{blue}{$94.59 \pm 0.19$} & $39.75 \pm 0.43$ & \textcolor{violet}{$71.81 \pm 0.60$} & $81.60 \pm 0.59$ & $91.35 \pm 0.14$ & $83.30 \pm 0.32$ & \textcolor{violet}{$87.94 \pm 0.24$} & $\mathbf{4.33}$ \\
\midrule
MaskGAE & \textcolor{blue}{$49.98 \pm 0.48$} & \textcolor{blue}{$61.93 \pm 0.18$} & $57.31 \pm 0.42$ & \textcolor{violet}{$58.74 \pm 0.72$} & $88.62 \pm 0.45$ & $93.31 \pm 0.28$ & \textcolor{blue}{$41.13 \pm 0.30$} & $68.69 \pm 0.58$ & \textcolor{blue}{$83.55 \pm 0.48$} & $91.24 \pm 0.12$ & \textcolor{blue}{$86.30 \pm 0.23$} & $87.23 \pm 0.17$ & $\mathbf{4.17}$ \\
GraphMAE & $44.01 \pm 0.35$ & $53.14 \pm 0.29$ & $57.73 \pm 0.28$ & $57.23 \pm 0.48$ & $90.43 \pm 0.21$ & $93.89 \pm 0.28$ & $40.31 \pm 0.19$ & $70.29 \pm 0.48$ & $80.56 \pm 0.82$ & $87.53 \pm 0.38$ & $77.55 \pm 0.50$ & $85.28 \pm 0.15$ & $\mathbf{6.00}$ \\
GraphMAE2 & $44.62 \pm 0.60$ & $55.15 \pm 0.41$ & \textcolor{blue}{$58.28 \pm 0.28$} & $55.81 \pm 0.69$ & $89.48 \pm 0.51$ & $93.12 \pm 0.25$ & $40.48 \pm 0.39$ & $70.32 \pm 0.25$ & $81.82 \pm 1.06$ & $89.06 \pm 0.29$ & $81.60 \pm 0.43$ & $85.80 \pm 0.26$ & $\mathbf{5.33}$ \\
\midrule
GrASP & \textcolor{red}{$50.87 \pm 0.22$} & \textcolor{red}{$62.69 \pm 0.09$} & \textcolor{red}{$59.35 \pm 0.23$} & \textcolor{red}{$59.76 \pm 0.91$} & \textcolor{red}{$91.88 \pm 0.20$} & \textcolor{red}{$95.01 \pm 0.22$} & \textcolor{red}{$41.43 \pm 0.24$} & \textcolor{red}{$73.00 \pm 0.40$} & \textcolor{red}{$84.49 \pm 0.74$} & \textcolor{red}{$92.99 \pm 0.14$} & \textcolor{red}{$86.69 \pm 0.26$} & \textcolor{blue}{$88.04 \pm 0.28$} & \textcolor{red}{$\mathbf{1.08}$} \\
\bottomrule
\end{tabular}
}
\end{center}
\end{table*}

To further verify the robustness of our key observations and obtain more reliable results, we evaluate two additional approaches: the contrastive method EPAGCL~\citep{EPAGCL} and the generative method GraphMAE2~\citep{GraphMAE2}. Table~\ref{tab:extended-eval} provides the results of the evaluation.

These results are largely consistent with the conclusions from the main text: the considered generative methods generally perform worse than the contrastive ones. In particular, GraphMAE2 improves over GraphMAE, but still lags behind all considered contrastive methods. EPAGCL is slightly weaker than the other contrastive methods, yet it still outperforms both GraphMAE and GraphMAE2. However, we also note that EPAGCL performs slightly worse than MaskGAE. We believe that this does not contradict our general claims. Indeed, we cannot claim that every contrastive method outperforms every generative one, since being contrastive does not by itself make a method strong. However, when comparing strong contrastive methods with strong generative methods, our observations still hold: both GRACE and BGRL outperform all previous generative methods considered.

\newpage

\begin{table*}[t!]
\caption{Hyperparameter search space. Here, ``low'' specifies the lower bound, ``high'' specifies the upper bound, ``step'' is an optional step size in a grid (``--'' means that we use the whole interval instead of a discrete grid), ``log'' indicates whether the space has a logarithmic scale (used, for example, to measure the similarity of different values of the hyperparameter during hyperparameter optimization), and ``type'' indicates the type of the considered hyperparameter (integer or floating point number).} 
\label{table:space_hyperparms}
\vspace{-8pt}
\begin{center}
\begin{footnotesize}
\begin{tabular}{l rrrcc}
\toprule
 & low & high & step & log & type \\

\midrule
\multicolumn{6}{c}{General} \\
\midrule

\texttt{dropout} & 0.0 & 0.5 & 0.1 & false & float \\
\texttt{n\_layers} & 1 & 5 & 1 & false & int \\
\texttt{d\_hidden} & 64 & 512 & 64 & false & int \\
\texttt{lr} & 0.0001 & 0.02 & -- & true & float \\

\midrule
\multicolumn{6}{c}{GRACE} \\
\midrule

\texttt{p\_drop\_edge\_first} & 0.0 & 0.8 & 0.1 & false & float \\
\texttt{p\_mask\_feat\_first} & 0.0 & 0.8 & 0.1 & false & float \\
\texttt{p\_drop\_edge\_second} & 0.0 & 0.8 & 0.1 & false & float \\
\texttt{p\_mask\_feat\_second} & 0.0 & 0.8 & 0.1 & false & float \\
\texttt{temperature} & 0.01 & 1.0 & -- & true & float \\

\midrule
\multicolumn{6}{c}{BGRL} \\
\midrule

\texttt{p\_drop\_edge\_first} & 0.0 & 0.8 & 0.1 & false & float \\
\texttt{p\_mask\_feat\_first} & 0.0 & 0.8 & 0.1 & false & float \\
\texttt{p\_drop\_edge\_second} & 0.0 & 0.8 & 0.1 & false & float \\
\texttt{p\_mask\_feat\_second} & 0.0 & 0.8 & 0.1 & false & float \\
\texttt{ema\_decay} & 0.98 & 0.999 & -- & true & float \\

\midrule
\multicolumn{6}{c}{GraphMAE} \\
\midrule

\texttt{p\_mask\_feat} & 0.5 & 0.9 & 0.05 & false & float \\
\texttt{p\_replace} & 0.0 & 1.0 & 0.05 & false & float \\
\texttt{scaling\_factor} & 1.0 & 4.0 & 0.5 & false & float \\

\midrule
\multicolumn{6}{c}{MaskGAE} \\
\midrule

\texttt{coef\_degree} & 0.00001 & 0.1 & -- & true & float \\
\texttt{p\_anchor} & 0.2 & 0.8 & 0.1 & false & float \\
\texttt{n\_walks\_per\_anchor} & 1 & 4 & 1 & false & int \\
\texttt{walk\_len} & 2 & 8 & 1 & false & int \\

\midrule
\multicolumn{6}{c}{GrASP} \\
\midrule

\texttt{coef\_degree} & 0.00001 & 0.1 & -- & true & float \\
\texttt{p\_mask\_edge} & 0.2 & 0.8 & 0.1 & false & float \\
\texttt{p\_corrupt\_feat} & 0.2 & 0.8 & 0.1 & false & float \\
\texttt{coef\_feat} & 0.1 & 10.0 & -- & true & float \\

\bottomrule
\end{tabular}
\end{footnotesize}
\vspace{140pt}
\end{center}
\end{table*}

\clearpage


\end{document}